# Causal Prediction of Time to Sleep Onset from a Four-Channel Consumer EEG Headband

**Volodymyr Sokhatskyi**
SciForce · challenge team `tcs2012`
`vova.sokhatskyi@gmail.com`

Code: `github.com/vsokhatskyi/neural-interfaces-2026-task-3-sleep-onset-final-system`

## Abstract

Track 3 of the EEG/EMG Foundation Challenge 2026 is about predicting when a person falls asleep. A four-channel consumer EEG headband streams the recording in 5-s windows; after each one, using only the past, a prediction is due of the time left until the first N2 epoch. The score, a binned, weighted mean absolute error (W-bMAE), puts 53 % of its weight on the last 40 s before onset. This entry pools 24 small causal networks (GRUs and causal transformers over hand-crafted features and learned window encoders) and reports the time that minimises the expected metric under the pooled posterior. It placed second on the sealed test set with 31.59 s, level with the winner; the organisers’ audit confirmed both. Midway through the challenge the sealed recordings lost their opening minutes, so a seeded ablation runs on cross-validation streams cut the same way. Training on streams that start at random points is worth 13.9 s to one network, more than any architecture change; models trained on uncut streams fell to the score of a constant on cut ones. The decision rule is worth 20 s over the posterior median, and plain MAE regression scores worse than a constant. Several training changes that improved every network made the pool worse by making the networks alike. Perturbation tests show that the networks rely on the ear electrodes and read the balance between frequency bands.

## 1 Introduction

The transition from wake to sleep is gradual [1]. AASM scoring marks sleep onset at the first epoch scored as sleep [2]. Consumer EEG headbands have been validated in laboratory studies [3, 4] and used to record sleep at home [5]. A causal estimate of the time left to sleep onset would let such a device act around the transition. Track 3 of the EEG/EMG Foundation Challenge 2026 [6] asks models to predict the time to the first N2 epoch from a Muse headband stream. The signal from four dry electrodes contains drifts and artifacts. Each night has one label and no hypnogram. The metric weighs errors near onset more heavily. Midway through the challenge the organisers removed the opening minutes of every sealed recording, so models that had learned where a recording starts lost their advantage overnight.

Deep networks stage sleep from polysomnography [7, 8, 9] and wearable EEG [4], and EEG foundation models are pretrained on large corpora [10]; here the target is a time to an event. The stream-start effect is a case of shortcut learning [11]. The decision rule is a Bayes decision under a weighted absolute loss, minimised by a weighted quantile [12], and the pool analysis uses the ambiguity decomposition of ensembles [13, 14].

**Contributions.** (i) A causal streaming system that placed second, level with the best sealed score, and retrains bit for bit on the same GPU, driver and torch build [15]. (ii) A cut-stream evaluation that tracked the sealed score (ratio 0.95–0.96) and a seeded ablation with subject-bootstrap intervals: the training regime and the decision rule each matter more than any architecture choice. (iii) An exact decomposition of a pool’s cross-entropy into member error and diversity, which explains why gains on single networks often vanish in the pool. (iv) Perturbation tests of which electrodes and frequency bands the networks read.

## 2 Task, data and evaluation

**Data.** The public release (NEMAR `nm000287` v1.0.0 [16]) holds 540 home recordings of 203 participants (1–5 nights each): TP9 and TP10 behind the ears, AF7 and AF8 on the forehead, sampled at 128 Hz and supplied to the model unfiltered, in microvolts. Each recording has one label, the time of the first N2 epoch (60–1500 s after the start). Every 5 s the model receives the newest 5-s window ($4 \times 640$ samples) and predicts $y = \min(\text{time to N2}, 600)$ s; the windows before N2 give 80,975 evaluation windows. State may be kept within a recording, nothing carries over between recordings, and no metadata is given. No entry uses external data or pretrained weights.

**Metric.** The windows of a recording are split into bins of true remaining time, $B_0 = [0, 40)$, $B_1 = [40, 90)$, $B_2 = [90, 300)$, $B_3 = [300, 600]$ s, and

$$\text{W-bMAE} = \frac{\sum_b \beta_b \, \text{MAE}_b}{\sum_{b:\, B_b \neq \varnothing} \beta_b}, \quad \beta = (10, 5, 3, 1), \tag{1}$$

where $\text{MAE}_b$ is the mean absolute error over $B_b$. Scores are averaged separately over recordings of seen and of unseen subjects, and the two means are averaged. A window in the last 40 s weighs about 75 times as much as one more than 5 min out.

**Protocol change.** Until 16 November 2026 sealed recordings were streamed from their start; the organisers then removed their opening minutes (length unpublished) and rescored all entries. Since then, elapsed time since the first window no longer tells how long the person has been lying down.

**Evaluation.** Cross-validation with five folds over subjects: each test fold holds unseen subjects and held-out nights of seen ones. *CV* streams the test recordings from their start. *tCV* removes their first 3, 5, 7 and 10 min, restarts elapsed time and every baseline at the first delivered window, and averages over the four cuts. A constant 35 s scores 61.94 on CV and 51.85 on tCV. Numbers are means over training seeds; paired differences carry a 95 % interval from a bootstrap over subjects, combined with the seed spread for single networks.

## 3 Method

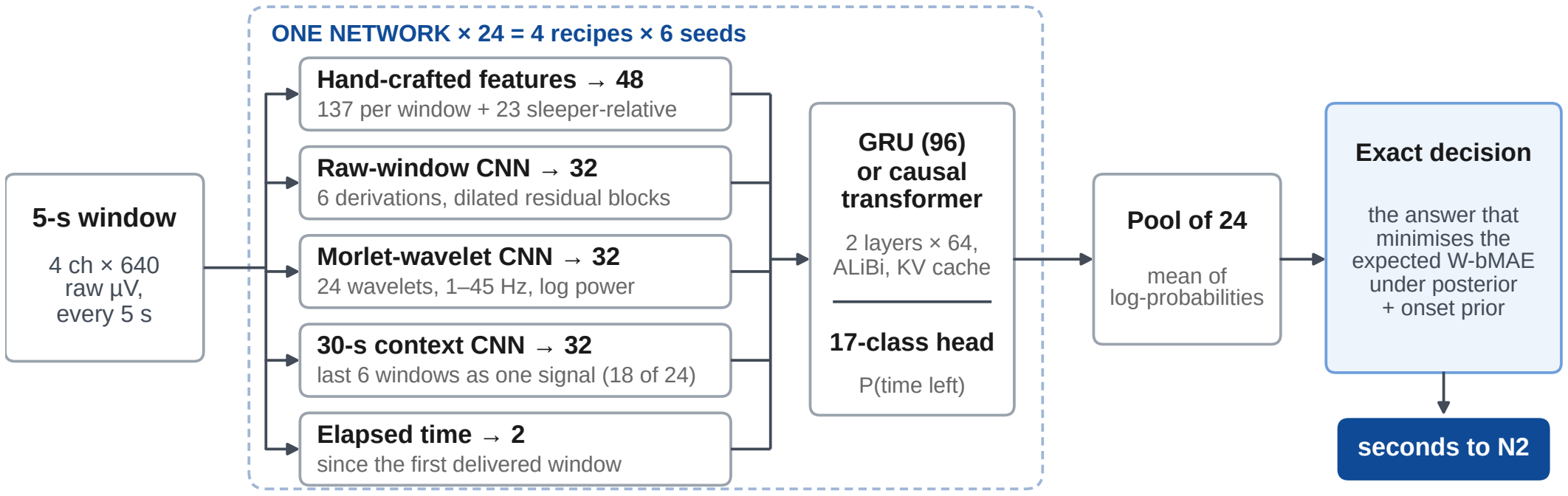

**Figure 1:** One network reads each 5-s window through up to five branches, steps a GRU or causal transformer and outputs a distribution over 17 classes of time left. The pool averages 24 networks’ log-probabilities; an exact, unlearned decision turns it into seconds.

**One network.** All filtering runs inside the model, on the raw window (Fig. 1). Up to five branches encode a window: (i) 137 hand-crafted features (log and relative powers in seven bands, Hjorth parameters [17], spectral edge, DC offset, mains power, correlations) of the four channels and two bipolar derivations, plus 23 *sleeper-relative* features (log band powers minus their median over the stream’s first 3 min); (ii) a raw-window CNN with sign-log companding and dilated residual blocks; (iii) a Morlet-wavelet encoder [18]: 24 wavelets over 1–45 Hz, log power at 0.25-s steps, a small CNN; (iv) in three of four recipes, a 30-s context CNN over the last six windows as one signal; (v) elapsed time since the first delivered window. A GRU [19] with 96 units, or a two-layer pre-LN causal transformer [20] of width 64 whose only order information is ALiBi recency biases [21], integrates the windows. The head outputs 17 classes of remaining time, finer near onset (edges 0, 10, …, 60, 75, 90, 120, 150, 200, 250, 300, 400, 500, 600 s).

**Training on cut streams.** In every epoch each recording starts at a cut drawn uniformly from $\{0, 5, \ldots, 300\}$ s, and everything counted from the stream start (elapsed time, baselines, context buffer, the loss’s metric weights) restarts at the first kept window, so serving needs nothing special. The loss combines the class head’s cross-entropy, a metric-weighted L1 on a regression head that is not served, and an auxiliary cross-entropy on each window encoder’s own embedding. The auxiliary losses also use the 300 s after N2, labelled “onset reached”. During training the sequence model processes these windows, and its classification and regression losses mask them out. Augmentation is drawn per recording: a left/right swap, a gain per channel (0.7–1.4), white noise ($\leq 1$ µV) and channel drop (a channel zeroed for the whole recording, $p = 0.15$). Each network is trained with AdamW [22] for a fixed number of epochs on all 540 recordings; its end-of-epoch weights are averaged over the last quarter of training, and batch norm is then refit [23].

**Table 1:** The four recipes of the final pool (in the repository: `pa`, `pa+ctx`, `tpa+ctx`, `tpe+post+ctx`). tCV of one network: mean ± s.d. over ten seeds. EMG: 45–55 Hz power without the mains line, its ratio to 30–45 Hz, and 1-min trends.

| Recipe | Sequence model | 30-s context | EMG | Parameters | Epochs | tCV, one network |
|---|---|---|---|---|---|---|
| GRU | GRU, 96 units | – | – | 304 k | 41 | 34.46 ± 0.18 |
| GRU-ctx | GRU, 96 units | yes | – | 522 k | 41 | 33.92 ± 0.13 |
| TF-ctx | causal transformer, 2 × 64 | yes | – | 526 k | 60 | 34.12 ± 0.21 |
| TF-ctx-EMG | causal transformer, 2 × 64 | yes | yes | 526 k | 51 | 34.19 ± 0.15 |
| **S15**: pool of 24 = 4 recipes × 6 seeds | | | | 11.3 M | | **33.22** |

**Pool and exact decision.** The final entry, S15, pools six seeds of four recipes (Table 1) by averaging their class log-probabilities, a normalised geometric mean $q \propto \prod_m p_m^{1/M}$. At time $t$ since the first delivered window, each class’s probability is spread over onset times $T \geq t$ (a 5-s grid) in proportion to the prior $\pi(T)$ of onsets that the training cuts induce:

$$p_t(T) \propto \frac{\pi(T)\, q_{c(T)}}{Z_{c(T)}(t)}, \quad Z_c(t) = \sum\nolimits_{T' \geq t,\, c(T')=c} \pi(T'), \tag{2}$$

where $c(T)$ is the class of $\min(T - t, 600)$: each class keeps its probability, and onsets already passed get none. Were $T$ the true onset, the current window would carry the metric weight $w_t(T) = \beta_b / (n_b(T) \sum_{b'} \beta_{b'})$, with $b$ its bin, $n_b(T)$ the number of windows such a stream has in $b$, and the sum over its non-empty bins. The expected metric is minimised by a weighted median [12]:

$$\hat{y}_t = \arg\min\nolimits_{\hat{y}} \sum\nolimits_{T \geq t} p_t(T)\, w_t(T)\, |\hat{y} - \min(T - t, 600)|. \tag{3}$$

Nothing in this step is learned. Fused into one file, the 24 networks cost 9.55 ms per window on an RTX 2080 SUPER; the sealed run took 18 of the 60 allowed minutes.

# 4 Results

## 4.1 Main result

**Table 2:** Selected entries, W-bMAE in seconds. CV: uncut streams; tCV: cut streams. Sealed: the organisers’ scores before and after the opening minutes were removed.

| Entry | Training streams | Networks | CV | tCV | Sealed, uncut | Sealed, cut | Sealed / tCV |
|---|---|---|---|---|---|---|---|
| constant 35 s | – | – | 61.94 | 51.85 | – | – | – |
| S6 | uncut | 18 | 35.97 | 42.88 | 35.20 | 52.31 | 1.22 |
| S9 | cuts of 0–5 min | 18 | – | 33.55 | – | 32.16 | 0.959 |
| S11 | cuts of 0–5 min | 12 | – | 33.15 | – | 31.77 | 0.958 |
| **S15 (final)** | cuts of 0–5 min | 24 | 37.11 | 33.22 | – | **31.59** | 0.951 |

S15 scored 31.59 s on the sealed set and placed second on the final leaderboard, with the same score as the first-placed entry (Table 2); the organisers’ audit confirmed the score and the place. The first five lie within 0.11 s, about one seed draw of S15 (0.08 s s.d.). For every entry trained on cut streams the sealed score was 0.95–0.96 × tCV, and steps between entries arrived almost in full (S9 → S11: −0.40 on tCV, −0.39 sealed). S6, the best entry trained on uncut streams, had scored 0.98 × CV under the original protocol, then lost 17.1 s when the start was cut and fell to the level of a constant.

## 4.2 Train for the cut

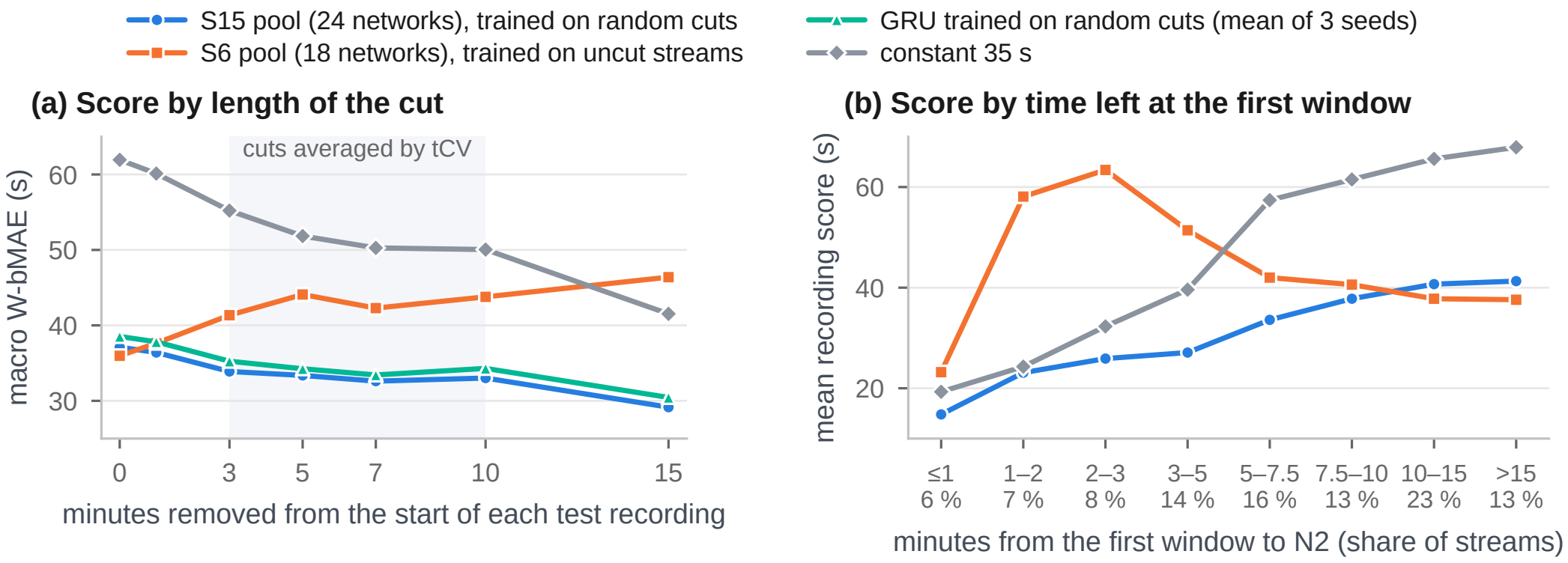

**Figure 2:** (a) Score by the minutes removed from the start of every test recording over five folds. The GRU curve averages three seeds. Shading marks the cuts tCV averages. (b) Mean recording score by the time from the first delivered window to N2 (tCV cuts): uncut training fails when N2 comes 1–5 min into the stream.

Rescored on cut streams without retraining, 30 recipes trained on uncut streams lost their ranking (rank correlation between CV and tCV −0.25). The S6 pool, best on CV, scored 42.88 on tCV, no better than a GRU over the hand-crafted features (41.62). It fails where a cut hurts (Fig. 2b): with 1–3 min left at the first window it scores 58–63 per recording against 24–32 for a constant. From CV to tCV, models that attend over the whole stream got 9–29 s worse. A constant improved by 10 s, and a temporal CNN with a fixed receptive field lost nothing. This pattern is consistent with the models learning that the first minutes of a stream are far from N2. Retrained on random cuts, a network is 13.9 s better on tCV (Fig. 3) and only 0.4 s worse on uncut streams. Every recipe trained this way lands within 33.8–35.0, and four sequence-model families (GRU, causal transformer, temporal CNN, GRU with attention) within 0.6 s of each other.

## 4.3 What each component is worth

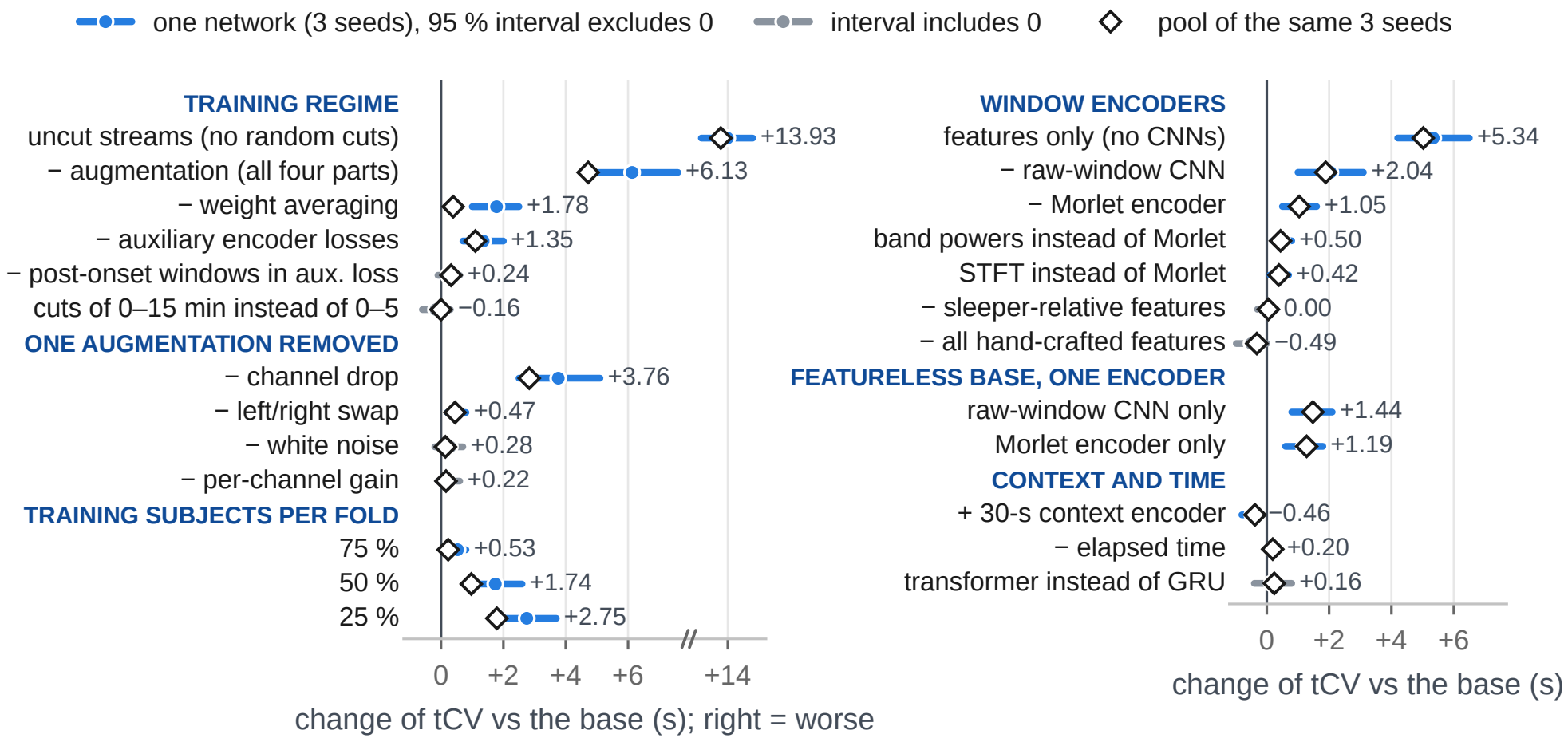

**Figure 3:** Ablation of the GRU recipe (base tCV 34.44 ± 0.17 over 11 seeds: Table 1’s ten and one more). Each arm changes one thing (three seeds): tCV change against the base, 95 % interval (subject bootstrap and seed spread); diamonds compare 3-seed pools. Featureless base: the base without its 160 hand-crafted inputs.

Fig. 3 ablates the cheapest recipe. **The regime comes first:** cut-stream training (13.9 s), then augmentation (6.1 s), of which channel drop alone gives 3.8 s. **The learned encoders carry the model:** a GRU over the hand-crafted features alone loses 5.3 s, but removing the raw CNN (2.0 s) or the Morlet encoder (1.05 s) costs less than half of that, as each partly stands in for the other; Morlet wavelets beat an STFT or band powers by 0.4–0.5 s. A single GRU does not need the hand-crafted features: without all 160 it is 0.49 s better (0.56 s over five seeds, better on each; the transformer does not gain). The auxiliary encoder losses are worth 1.35 s and the context encoder 0.46 s. Weight averaging is worth 1.8 s to one network but 0.4 s to a pool of three. Across the fractions tested within each fold, doubling the number of training subjects improved tCV by about 1.4 s.

## 4.4 The decision rule matters more than any network change

**Table 3:** Reading a posterior, and training a regression (tCV in seconds; $\Delta$ against the first row of each block, with its 95 % interval).

| Decision or training | tCV | $\Delta$ | 95 % interval |
| --- | ---: | ---: | ---: |
| *S15’s pooled class probabilities, read by …* | | | |
| the exact expected-metric decision, Eqs. (2)–(3) (served) | 33.22 | | |
| a metric-weighted median of the class mid-points (no prior inside a class) | 34.53 | +1.31 | [0.64, 2.06] |
| the median of the class mid-points | 53.52 | +20.3 | [17.0, 23.6] |
| *The GRU recipe (three seeds) trained as …* | | | |
| class head + exact decision (served) | 34.31 | | |
| its regression head, trained next to the class heads (metric-weighted L1) | 34.56 | +0.25 | [−0.10, 0.58] |
| a regression alone, metric-weighted L1 | 36.20 | +1.89 | [1.08, 2.67] |
| a regression alone, MAE | 67.95 | +33.6 | [28.5, 39.2] |
| constant 35 s (for reference) | 51.85 | +17.5 | [16.0, 19.0] |

On the same pooled posteriors, the exact decision beats the posterior’s median by 20.3 s (Table 3): as the metric weighs the last 40 s so heavily, the right answer lies far below the median, and the prior inside each class adds 1.3 s. The MAE-only regression aims at the median and scores worse than a constant. Its three-seed pool predicts N2 41–73 s too late in the three bins nearest onset. Twice the epochs change its tCV by only −0.92 s [−2.58, 0.90] (one seed). The organisers’ regression baselines EEGNet [24] and CTNet [25] barely beat a constant on the public test (60.6 and 60.1 against 60.7) [26]. The metric’s own weighted L1 stays 1.9 s behind, 1.6 s of it because the class losses also train the shared layers.

## 4.5 Pooling: gains on single networks do not always survive

The 24-network pool is 0.97 s [0.83, 1.10] better than its average network. Mixing recipes beats more seeds of one, and returns shrink fast: $\text{tCV} \approx 33.17 + 0.18 / k$ for $k$ seeds of the four recipes. The families err in different places: the GRUs are 3.5–5 s better when N2 comes within 2 min of the first window, the transformers 3–4 s better with 5–7.5 min left. For a geometric pool, exactly at every window with true class $y$,

$$\mathrm{CE}(q, y) = \frac{1}{M} \sum\nolimits_m \mathrm{CE}(p_m, y) - D, \quad D = \frac{1}{M} \sum\nolimits_m \mathrm{KL}(q \,\|\, p_m) \geq 0, \tag{4}$$

**Table 4:** Training changes, on the members and on the pool: tCV, the members’ cross-entropy (nats), diversity $D$ (Eq. 4) and the mean disagreement between the members’ decisions (s). Pools: one network per recipe, the arm’s in place of their twins (rows 1–3); a GRU and a transformer (row 4); six recipes (row 5); one per recipe plus three featureless or three feature networks (row 6). Members’ tCV is the mean over the pool.

| Change (seeds) | Members’ tCV | Pool tCV | Members’ CE | $D$ | Disagreement |
| --- | ---: | ---: | ---: | ---: | ---: |
| artifact bursts (1) | −0.054 | **+0.064** | −0.0043 | −0.0031 | −0.74 |
| class-loss weight 0.25 (1) | −0.103 | **+0.043** | −0.0031 | −0.0031 | −0.94 |
| GRU learning rate 0.001 (3) | −0.127 | **+0.056** | −0.0037 | −0.0061 | −1.23 |
| + 30-s context encoder (3) | −0.178 | −0.192 | −0.0110 | +0.0022 | +0.00 |
| cuts of 0–5, not 0–15 min (3) | +0.025 | **−0.298** | +0.0035 | +0.0076 | +2.11 |
| featureless nets mixed in (3) | −0.169 | −0.107 | +0.0150 | −0.0013 | −0.20 |

so a pool gains from accurate members and from members that disagree [13, 14]. Applied to changes in training (Table 4), Eq. (4) shows that three settings that improved every network but made the pool worse cut diversity by 72–164 % of the members’ gain, and the decisions moved 0.7–1.2 s closer; the pool’s tCV follows this disagreement more than its cross-entropy. A narrower range of training cuts did the opposite (no better alone, 0.30 s better pooled), and the context encoder improved the members without making them alike. Featureless networks mixed in next to feature networks beat as many feature networks (0.11 s in Table 4, 0.06–0.07 s on independent seeds). Changes should be screened on pools, and on the metric.

### 4.6 What the networks read

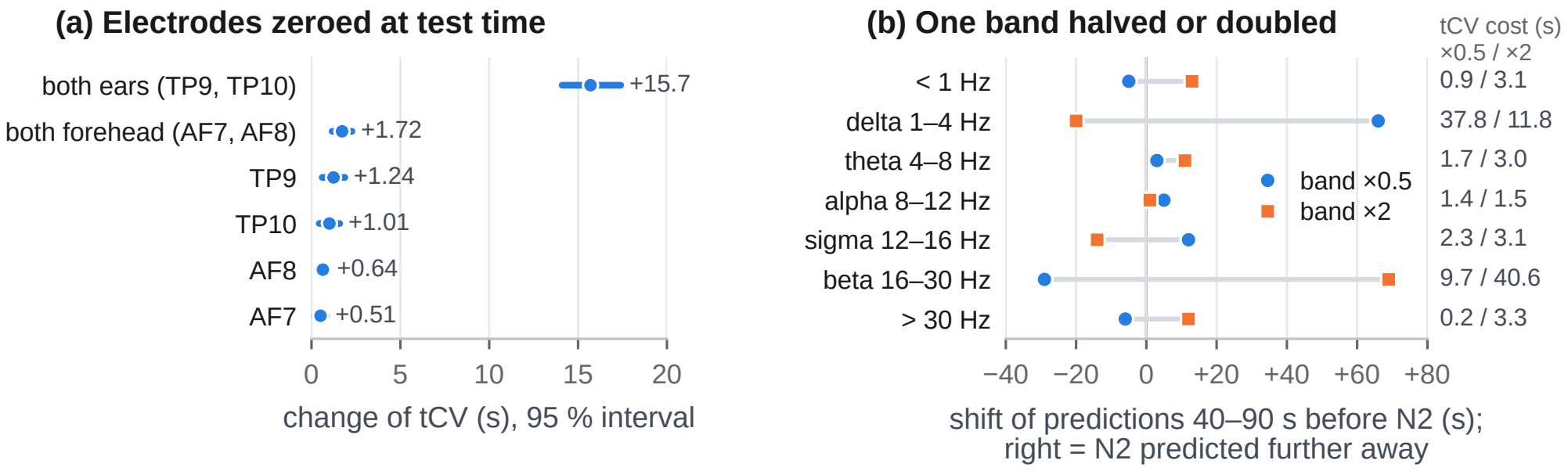

**Figure 4:** Trained networks scored on altered windows, three seeds each. (a) Featureless networks, electrodes zeroed in every window. (b) The GRU recipe, one band halved or doubled (±6 dB, zero-phase filter): shift of predictions 40–90 s before N2, and the tCV cost. The whole signal halved or doubled costs 0.9 or 3.4 s.

**Electrodes.** Zeroing both ear electrodes costs 15.7 s and leaves a network barely better than a constant (Fig. 4a); on uncut streams it then predicts windows more than 5 min out at 85 s (265 s with all four channels). One lost electrode costs 0.5–1.2 s, which channel drop in training made mild. Retrained on one pair, the ears alone lose 0.76 s, the forehead alone 7.7 s. **Bands.** Doubling 16–30 Hz costs 40.6 s and halving 1–4 Hz 37.8 s, against 3.4 s for doubling the whole signal: the networks read the balance between bands, not the amplitude (Fig. 4b). In the last 90 s before N2, more slow or less fast power moves predictions toward onset in all eight arms of delta, sigma, beta and > 30 Hz, with or without hand-crafted features, as the steepening of the EEG spectrum from wake into sleep would predict [27, 28]; more power in the spindle band (sigma) also reads as nearer N2. Alpha, the textbook marker of sleep onset, matters little on this montage. Noise beyond the training level is costly (5 µV: 13.5–16 s); stronger augmentation costs 0.5 s on clean data and saves 2.2–4.1 s under heavy noise, a doubled gain or lost ears.

## 5 Discussion and limitations

The largest gains came from matching the training to the test protocol and the decision to the metric; both apply to any streaming time-to-event task with an asymmetric metric. On tCV, the four cut-trained Morlet recipes had AUCs of 0.853–0.855 for detecting whether N2 was at least 5 min away. Their pools reached 0.860–0.861. In a separate window-level probe, frozen REVE embeddings [10] did worse than the hand-crafted features (window-level scores of 51–53 against 46). Most remaining error is far from onset: streams that start more than 5 min before N2 (65 % of them) score 34–41 s, those closer 15–27 s. More subjects remain the most reliable lever.

**Limitations.** All recordings, sealed ones included, come from one Muse S-family headband model; transfer to other headbands is untested. Without a hypnogram, model error and scorer disagreement are inseparable. The sealed cut length is unknown. About 400 runs on five fixed folds make the chosen pool’s tCV optimistic by about 0.05 s; the sealed scores are the unbiased check. Most comparisons rest on three seeds, and the perturbations are synthetic.

## 6 Conclusion

A pool of small causal networks with an exact expected-metric decision placed second in Track 3, level with the best sealed score. What mattered most was training on streams that start at random points and reading the posterior with the metric’s own weights; in the pool, diversity mattered as much as accuracy. Code, configurations, environment and the full study are public [15]. The workshop poster summarises S15 and its main ablation results [29]. On the GPU, driver and torch build that trained S15 one command reproduces its weights bit for bit; a retrain elsewhere is a new draw of the seeds, expected at $31.65 \pm 0.16$ s (2 s.d.).